\documentclass[letterpaper,10pt,conference]{ieeeconf}
\IEEEoverridecommandlockouts
\usepackage[T1]{fontenc}
\usepackage{amsmath,amssymb,amsfonts}
\usepackage{graphicx}
\usepackage{booktabs,multirow,array,tabularx}
\usepackage{xcolor,cite,siunitx,url,balance}
\let\labelindent\relax
\usepackage{enumitem}
\usepackage[caption=false,font=footnotesize]{subfig}
\usepackage[protrusion=false]{microtype}

\newcommand{\norm}[1]{\left\lVert #1 \right\rVert}

\title{A Lightweight Model with Structured Actuation Memory for
Full-Centerline Prediction of a Tendon-Driven Continuum Robot}

\author{Merium Fazal Abbasi, Saood Ahmad, Abdalla Swikir, and Ke Wu%
\thanks{\raggedright All authors are with Robotics, Division of Computing and Mathematical Sciences,
Mohamed bin Zayed University of Artificial Intelligence (MBZUAI),
Abu Dhabi, United Arab Emirates.
\protect\url{merium.abbasi@mbzuai.ac.ae},
\protect\url{Saood.Ahmad@mbzuai.ac.ae},
\protect\url{Abdalla.Swikir@mbzuai.ac.ae},
\protect\url{Ke.Wu@mbzuai.ac.ae}}}

\begin{document}
\maketitle
\begin{abstract}
Reliable whole-body models are needed for collision-aware planning and shape-aware control of continuum robots. In tendon-driven systems, however, friction, slack, and transmission hysteresis cause the same tendon command to produce different shapes depending on the preceding loading path. This paper presents a compact, command-only model for history-dependent full-centerline prediction. The model factorizes temporal and spatial structure. A ten-dimensional causal state combines current actuation, filtered rate, and multiscale vector-stop memory, while eight learned bend modes and fixed-length kinematics represent the robot centerline. A linear readout augmented with Gaussian radial-basis features maps the history state to the bend-mode amplitudes, yielding a finite-dimensional and analytically differentiable state-space model. We evaluate the method on 14 held-out physical trajectories of a tendon-driven continuum robot. The model achieves a mean pointwise centerline error of \(16.05\pm0.26\,\mathrm{mm}\), or \(3.62\pm0.06\%\) of backbone length. In 195 pairs of states reached at nearly identical commands after different loading paths, structured history reduces prediction error by \(29.2\%\) relative to a current-command model. The proposed model also outperforms the evaluated GRU, LSTM, and causal-TCN baselines. Compared with the closest baseline, a 69,591-parameter GRU, it reduces error by \(9.1\%\) using a 216-coefficient readout and 608 stored values in total. Sequential prediction with an analytic Cartesian Jacobian requires \(50.43\,\mu\mathrm{s}\) median computation time. These results show that structured actuation memory can resolve substantial command-to-shape ambiguity while providing an efficient full-backbone model suitable for future optimization-based planning and control.

\end{abstract}

\begin{keywords}
soft robotics, tendon-driven continuum robots, reduced-order modeling,
hysteresis, shape prediction, system identification, real-time prediction
\end{keywords}

\section{Introduction}
\label{sec:introduction}

Continuum robots exploit slender, compliant bodies to achieve distributed deformation~\cite{russo2023continuum}, enabling operation in confined and cluttered environments. Their bodies can establish contact along their length and participate directly in task execution~\cite{graule2022contactimplicit}. When task objectives or constraints are distributed over the robot body, the tip pose alone does not provide the geometry required for collision-aware motion planning~\cite{kuntz2020complete}. Full-body configuration models consequently provide an important predictive basis for model-based planning and shape-aware control~\cite{dellasantina2023softcontrol}. This creates a central modeling requirement: relating robot actuation to its distributed configuration with sufficient fidelity and efficiency for planning and control.

Physics-based approaches address this requirement at different levels of fidelity. Early geometric formulations introduced constant- and piecewise-constant-
curvature descriptions~\cite{webster2010pcc}, but they become restrictive for hysteretic TDCRs with strongly varying curvature~\cite{rao2021tdcrbenchmark}.
Mechanics-based formulations subsequently modeled tendon compliance,
general routing, and distributed deformation through beam and
Cosserat-rod theories~\cite{camarillo2008mechanics,rucker2011tendon,
renda2020geometric,tummers2023cosserat}. Their accuracy, however,
depends on material, routing, friction, and boundary
parameters~\cite{rao2021tdcrbenchmark,armanini2023overview,
till2019realtime}. A high-fidelity model of the robot investigated in this work would require identifying
spatially varying stiffness, guide-by-guide tendon contact and friction,
tendon compliance and slack, and changing body-contact conditions.
These requirements increase both the identification burden and numerical
complexity of mechanics-based approaches~\cite{armanini2023overview,till2019realtime}.

Learning-based models offer a complementary route by identifying actuation-to-state relations directly from robot data. Neural dynamic models have supported predictive control of soft manipulators~\cite{thuruthel2017learning}, while Koopman embeddings provide finite-dimensional models for model-based control~\cite{bruder2021koopman}. For tendon-driven systems, temporal dependence has been represented using LSTMs~\cite{bai2022task}, command-history buffers~\cite{wang2024hysteretic}, and Preisach--RNN models of tendon-sheath transmission~\cite{kim2022recurrent}. Separately, distributed deformation has been learned through polynomial backbone coefficients~\cite{kuntz2020complete}, physics-informed Cosserat surrogates~\cite{bensch2024pinn}, and low-dimensional strain models~\cite{valadas2025strain}. Recent studies have begun to combine temporal and spatial prediction. Cho et al. condition complete-shape prediction on the current and one preceding tendon configuration~\cite{cho2024hysteresis}, whereas Chen et al. augment current pressure with its loading direction~\cite{chen2025hysteresis}. Richer command histories have also been combined with online RGB observations for full-shape estimation under external loading~\cite{wang2025spatiotemporal}. Existing command-only full-shape models therefore retain only limited information about the preceding actuation path, while models using richer temporal information generally predict lower-dimensional quantities or rely on online body observations. How to account for extended actuation history in an efficient command-only full-body model remains insufficiently resolved.

\begin{figure*}[t]
    \centering
    \includegraphics[width=\textwidth]{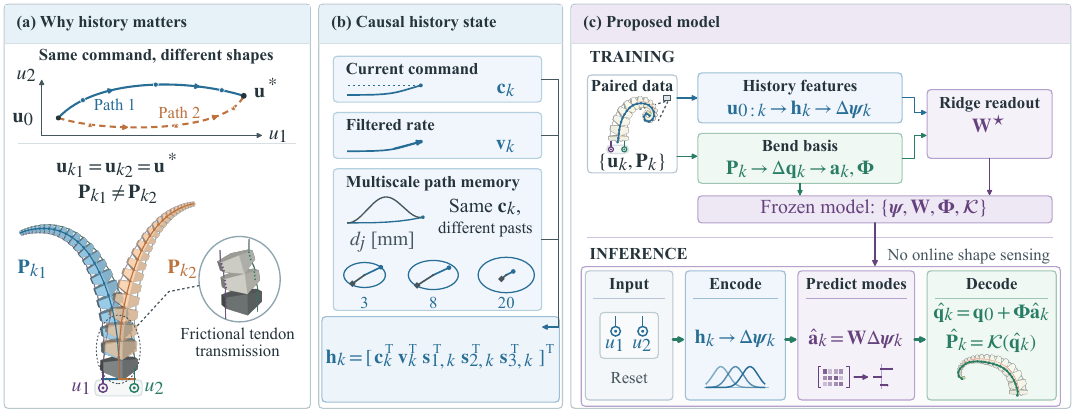}
    \caption{Overview of the proposed shape predictor.
    (a) Different loading histories yield distinct shapes at the same command.
    (b) Current command, filtered rate, and multiscale path memory form the history state.
    (c) Offline training learns a history-to-modal mapping; online inference reconstructs the full centerline from motor commands alone.}
    \label{fig:overview}
\end{figure*}

The key contribution is a representation-level factorization of history-dependent command-to-shape prediction: a bounded multiscale state encodes actuation history, while reduced bend modes and fixed-length kinematics represent spatial deformation. Learning only their coupling yields a compact, geometrically consistent, and differentiable model. Figure~\ref{fig:overview} summarizes the proposed history-aware
centerline-prediction framework and its offline and online stages. The main contributions are:
\par

\begin{itemize}

\item \textbf{Finite-dimensional representation of actuation history.}
We formulate a deterministic history state that combines current tendon actuation, filtered rate, and multiscale coupled vector-stop memory. The state retains loading-direction and reversal information needed to
distinguish identical commands reached through different paths, without storing the complete command sequence.

\item \textbf{Geometry-aware full-centerline prediction.}
We represent the spatial deformation of the centerline using a reduced basis of bend modes and reconstruct the centerline through fixed-length kinematics. This
factorization provides a compact prediction of the complete robot body while preserving the known backbone geometry.

\item \textbf{Physical validation of history dependence and model efficiency.}
Across 195 pairs of instants with nearly identical instantaneous tendon commands but different preceding loading paths, explicit history reduces error by 29.2\% relative to a current-command model. On 14 held-out trajectories,
the proposed model achieves $16.05\pm0.26\,\mathrm{mm}$ mean pointwise error and improves upon the closest neural baseline by 9.1\%, using a 216-entry readout versus 69,591 trainable parameters.

\end{itemize}

\section{Investigated Platform---SpiRob}
\label{sec:platform_robot}
SpiRob is a planar tendon-driven continuum robot formed by discretizing
and radially expanding a logarithmic spiral~\cite{wang2024spirobs}.
A compliant central layer provides elastic restoring force, while two antagonistic tendons routed through elongated guides drive curling and uncurling. Distributed tendon--guide contact makes the transmission frictional and history dependent~\cite{wang2024friction}. Each grasping operation begins from a prescribed fully curled reset that
approximates the designed logarithmic spiral and provides a repeatable initial configuration. The trajectories used for experimental evaluation start from this known initial configuration.

SpiRob presents two complementary modeling challenges. First,
its tapered, nonuniform geometry produces spatially varying curvature that is poorly represented by a single constant-curvature section. Second, its long tendon paths and large antagonistic excursions introduce slack take-up, frictional release, reversal, and rate-dependent effects. These
properties motivate representing the full centerline through coordinated bending modes and modeling tendon transmission phenomenologically through a structured command-history state.

\section{Problem Formulation}
\label{sec:problem}

Consider a planar continuum robot actuated by two tendons. At discrete
time step $k$, the commanded tendon displacements are
$\mathbf u_k=[u_{1,k},u_{2,k}]^{\mathsf T}\in\mathbb R^2$.
The robot centerline is represented by $N$ ordere Cartesian points
$\mathbf p_{i,k}=[p_{x,i,k},p_{y,i,k}]^{\mathsf T}\in\mathbb R^2$,
where $k$ is the temporal index and $i$ is the spatial index. The complete centerline is
\begin{equation}
\mathbf P_k
=
\begin{bmatrix}
\mathbf p_{1,k} & \cdots & \mathbf p_{N,k}
\end{bmatrix}^{\mathsf T}
\in\mathbb R^{N\times2}.
\label{eq:centerline}
\end{equation}

As illustrated in Fig.~\ref{fig:overview}, $\mathbf P_k$ is not uniquely
determined by the current command $\mathbf u_k$. Different loading paths can reach the same command $\mathbf u^*$ but produce different centerlines, $\mathbf P_{k_1}\neq\mathbf P_{k_2}$, owing to transmission hysteresis. We therefore seek a causal, history-dependent forward shape model
\begin{equation}
\widehat{\mathbf P}_k
=
F_{\boldsymbol\Theta}(\mathbf u_{0:k}),
\qquad
\mathbf u_{0:k}=(\mathbf u_0,\ldots,\mathbf u_k),
\label{eq:prediction_problem}
\end{equation}
 
where $\mathbf u_{0:k}$ is the time-ordered command history and
$\boldsymbol\Theta$ denotes the robot-specific model parameters.
Accordingly, $F_{\boldsymbol\Theta}$ is a causal command-to-shape model
rather than a conventional memoryless forward-kinematics map or a
force- and inertia-based dynamic model. Conditioned on a prescribed
reset configuration and the observed sampling times, the objective is
to identify $\boldsymbol\Theta$ such that
$\widehat{\mathbf P}_k$ approximates the measured centerline
$\mathbf P_k$.

This study considers a repeatable known reset configuration, planar
free-space motion, fixed geometry and pretension. External contact, payload-dependent deformation, out-of-plane motion, and changes in pretension are outside the present scope.

\begin{figure}[t]
\centering
\includegraphics[width=0.45\textwidth]{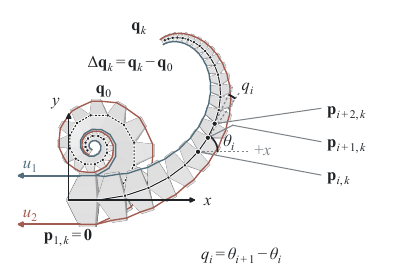}
\caption{Geometric notation for SpiRob.}
\label{fig:spirob_notation}
\end{figure}

\section{Method}
\label{sec:method}
The prediction problem in Eq.~\eqref{eq:prediction_problem} poses two
representation challenges, as illustrated in.
On the input side, retaining the complete command sequence would produce a representation
that grows with time. We therefore encode the command history in a
fixed-dimensional deterministic state. On the output side, the Cartesian
centerline is high-dimensional and constrained by the coupled geometry
of the backbone. We represent its reset-relative deformation using
inter-segment bends and retain only their dominant coordinated modes.
A compact nonlinear map predicts the modal amplitudes from the history
state, after which fixed-length kinematics reconstruct the complete
Cartesian centerline. The following subsections define these three
components.

\subsection{Structured Command-History State}
\label{sec:history_state}

The history state is designed to distinguish the same current command
reached through different loading paths. It is defined as
\begin{equation}
\mathbf h_k =
\begin{bmatrix}
\mathbf c_k^{\mathsf T} &
\mathbf v_k^{\mathsf T} &
\mathbf s_{1,k}^{\mathsf T} &
\cdots &
\mathbf s_{n_s,k}^{\mathsf T}
\end{bmatrix}^{\mathsf T}.
\label{eq:history_state}
\end{equation}

The components of the history state retain complementary information
about the current actuation, recent motion, and loading path at multiple
displacement scales. Let
$\Delta\mathbf c_k=\mathbf c_k-\mathbf c_{k-1}$ and
$\Delta t_k=t_k-t_{k-1}$.
Table~\ref{tab:history_components} summarizes the update and role of each
component. The projection $\Pi_\epsilon$ used in the path-memory update
is defined below.

\begin{table}[t]
\caption{Components of the command-history state.}
\label{tab:history_components}
\centering
\scriptsize
\setlength{\tabcolsep}{3pt}
\renewcommand{\arraystretch}{1.15}
\begin{tabularx}{\columnwidth}{
@{}>{\raggedright\arraybackslash}X
>{\raggedright\arraybackslash}p{0.29\columnwidth}@{}}
\toprule
\textbf{Component and construction} & \textbf{Represented behavior}\\
\midrule

\textit{Current actuation}\newline
$\displaystyle
\mathbf c_k=
\begin{bmatrix}
(u_{1,k}+u_{2,k})/2\\
u_{1,k}-u_{2,k}
\end{bmatrix}$
&
Current common and antagonistic tendon motion
\\[1mm]

\textit{Filtered rate}\newline
$\displaystyle
\mathbf v_k=(1-\alpha_k)\mathbf v_{k-1}
+\alpha_k\frac{\Delta\mathbf c_k}{\Delta t_k},
\quad
\alpha_k=\frac{\Delta t_k}{\tau_v+\Delta t_k}$
&
Recent motion direction and rate
\\[1mm]

\textit{Path memory}\newline
$\displaystyle
\mathbf s_{j,k}
=
\mathbf D_j\Pi_\epsilon\!\left(
\mathbf D_j^{-1}
(\mathbf s_{j,k-1}+\Delta\mathbf c_k)
\right)$
&
Loading path at displacement scale $\mathbf D_j$
\\
\bottomrule
\end{tabularx}
\end{table}

The transformed actuation \(\mathbf c_k\) separates motion shared by the
two tendons from their relative motion. The common coordinate captures
the tendons moving together, whereas the differential coordinate captures
one tendon contracting relative to the other. This antagonistic motion
is more directly associated with bending. The filtered-rate state
\(\mathbf v_k\) provides a smoothed estimate of recent motion direction
and rate, with \(\tau_v\) setting how quickly past rate information
decays.

The path states \(\mathbf s_{j,k}\) retain loading-path information at
multiple displacement scales. Each state is a bounded accumulator of
command increments with stick--slip-like behavior. The state follows
changes in the command while it remains inside its bound. At the
boundary, continued command motion in the same direction cannot move it
farther outward, whereas a command reversal moves it back into the
interior. This bounded evolution preserves reversal information even
after the current commands coincide. The matrix \(\mathbf D_j\) sets the
size and anisotropy of the corresponding elliptical bound. Smaller bounds
capture short reversals, whereas larger bounds retain longer command
excursions.

In the path-state update, \(\mathbf D_j^{-1}\) maps the elliptical bound
to the unit ball, \(\Pi_\epsilon\) confines the normalized state, and
\(\mathbf D_j\) restores the original command scale. The smooth
projection is
\begin{equation}
\Pi_\epsilon(\mathbf z)=
\frac{2\mathbf z}
{1+r_\epsilon+\sqrt{(1-r_\epsilon)^2+\epsilon^2}},
\qquad
r_\epsilon=\sqrt{\lVert\mathbf z\rVert_2^2+\epsilon^2},
\label{eq:smooth_projection}
\end{equation}
where \(\epsilon>0\) controls smoothing at the boundary. As
\(\epsilon\rightarrow0\), \(\Pi_\epsilon\) approaches Euclidean
projection onto the unit ball, and the path-state update approaches a
coupled vector-stop operator for rate-independent
hysteresis~\cite{brokate1996hysteresis,bobbio1997models}.

We use $n_s=3$, $\tau_v=25\,\mathrm{ms}$,
$\epsilon=10^{-4}$, and
$\mathbf D_j=\operatorname{diag}(d_j,2d_j)$ with
$d_j\in\{3,8,20\}\,\mathrm{mm}$. Thus,
$\mathbf h_k\in\mathbb R^{10}$, with
$\mathbf v_0=\mathbf s_{j,0}=\mathbf0$ at reset. 

\subsection{Low-Dimensional Shape Representation}
\label{sec:shape_representation}

The Cartesian points in $\mathbf P_k$ cannot vary independently because
adjacent points have fixed distances. We therefore describe the centerline
by generalized bending coordinates, $\mathbf q_k$. As illustrated in
Fig.~\ref{fig:spirob_notation}, let $\theta_{i,k}$ denote the orientation
from $\mathbf p_{i,k}$ to $\mathbf p_{i+1,k}$ and define
\begin{equation}
q_{i,k}=\theta_{i+1,k}-\theta_{i,k},
\qquad
\mathbf q_k=
\begin{bmatrix}
q_{1,k} & \cdots & q_{N-2,k}
\end{bmatrix}^{\mathsf T}.
\label{eq:bending_coordinates}
\end{equation}

With $\mathbf p_{1,k}=\mathbf0$, the initial orientation fixed, and the
adjacent-point distances known, the standard planar forward-kinematics map $\mathcal K$ uniquely reconstructs the centerline, which we denote by
$\mathbf P_k=\mathcal K(\mathbf q_k)$.

Since all trajectories begin from the same reset bend vector $\mathbf q_0$, we represent only the reset-relative, actuation-induced deformation
$\Delta\mathbf q_k=\mathbf q_k-\mathbf q_0$. Although
$\Delta\mathbf q_k\in\mathbb R^{N-2}$, the bends vary coherently rather
than independently. We therefore approximate the observed deformations
in a lower-dimensional linear subspace spanned by a set of orthonormal bending patterns.
\begin{equation}
\Delta\mathbf q_k
\approx
\boldsymbol\Phi\mathbf a_k
=
\sum_{\ell=1}^{n_a}
\boldsymbol\phi_\ell a_{\ell,k},
\qquad
\mathbf a_k
=
\boldsymbol\Phi^{\mathsf T}\Delta\mathbf q_k,
\label{eq:modal_representation}
\end{equation}
where
$\boldsymbol\Phi=
[\boldsymbol\phi_1,\ldots,\boldsymbol\phi_{n_a}]
\in\mathbb R^{(N-2)\times n_a}$ is the modal basis and
$\mathbf a_k\in\mathbb R^{n_a}$ contains its coordinates. Each basis
vector $\boldsymbol\phi_\ell$ describes a coordinated bending pattern
along the entire centerline, while $a_{\ell,k}$ specifies how strongly
that pattern is present. PCA obtains these patterns from the training
deformations and orders them by the amount of observed shape variation
they represent. During inference, the model predicts only the $n_a$ modal coordinates.
The bending coordinates and Cartesian centerline are then reconstructed as
\begin{equation}
\widehat{\mathbf q}_k
=
\mathbf q_0+\boldsymbol\Phi\widehat{\mathbf a}_k,
\qquad
\widehat{\mathbf P}_k
=
\mathcal K(\widehat{\mathbf q}_k).
\label{eq:shape_reconstruction}
\end{equation}

Thus, $\boldsymbol\Phi$ restricts predictions to dominant coordinated
deformations, while $\mathcal K$ preserves the fixed adjacent-point
distances, ensuring geometric consistency. For SpiRob, $n_a=8$ modal amplitudes represent 22 bending
coordinates and reconstruct all $N=24$ centerline points.

\subsection{History-to-Modal Mapping}
\label{sec:history_to_modal}

The preceding sections represent the command history by $\mathbf h_k$
and the centerline deformation by the modal coordinates $\mathbf a_k$.
We now construct a map from $\mathbf h_k$ to $\mathbf a_k$.

Because the components of $\mathbf h_k$ have different units and
scales, each coordinate is standardized using the training-set
statistics as
$\overline{\mathbf h}_k
=\mathbf S_h^{-1}(\mathbf h_k-\boldsymbol\mu_h)$,
where $\boldsymbol\mu_h$ and the diagonal matrix $\mathbf S_h$
contain the training-set means and standard deviations, respectively.
The standardized state is augmented with a constant term and Gaussian
radial-basis features to form the nonlinear history feature vector $\boldsymbol\psi(\overline{\mathbf h})$:

\begin{equation}
\begin{aligned}
\boldsymbol\psi(\overline{\mathbf h})
&=
\left[
1\;\;
\overline{\mathbf h}^{\mathsf T}\;\;
\left(
\exp\!\left[
-\frac{
\lVert\overline{\mathbf h}-\boldsymbol\zeta_\ell\rVert_2^2
}{
2n_h\sigma^2
}
\right]
\right)_{\ell=1}^{L}
\right]^{\mathsf T},\\
\Delta\boldsymbol\psi_k
&=
\boldsymbol\psi(\overline{\mathbf h}_k)
-\boldsymbol\psi(\overline{\mathbf h}_0).
\end{aligned}
\label{eq:lifted_history}
\end{equation}

Here, $n_h=\dim(\mathbf h_k)$,
$\boldsymbol\zeta_\ell$ is the $\ell$th RBF center, and $\sigma$ is the
common bandwidth. The standardized coordinates capture the global trend,
while the Gaussian features provide smooth local nonlinear corrections.
Subtracting the reset features ensures
$\Delta\boldsymbol\psi_0=\mathbf0$.

The lifted history features are mapped linearly to the modal coordinates:
\begin{equation}
\begin{aligned}
\widehat{\mathbf a}_k
&=\mathbf W\Delta\boldsymbol\psi_k,\\
\mathbf W^\star
&=\arg\min_{\mathbf W}
\sum_{r\in\mathcal D_{\mathrm{tr}}}
\sum_{k=1}^{K_r}
w_{r,k}
\left\lVert
\mathbf a_{r,k}
-\mathbf W\Delta\boldsymbol\psi_{r,k}
\right\rVert_2^2\\
&\quad+\lambda\lVert\mathbf W\rVert_F^2 .
\end{aligned}
\label{eq:modal_readout}
\end{equation}
Here, $r$ indexes the training trajectories, \(K_r\) is the number
of samples in trajectory \(r\), $w_{r,k}$ is the sample weight. The sample weights $w_{r,k}$ emphasize motion and transitions, downweight terminal low-motion samples, and are normalized to unit mean within each training trajectory. $\lambda$ is the ridge
regularization coefficient. The map is linear in the lifted features but
nonlinear in the original history state.

As summarized in Fig.~\ref{fig:overview}, training uses paired
command--shape trajectories to construct $\mathbf h_{r,k}$ and
$\mathbf a_{r,k}$ and identify $\mathbf W$. During inference, motor
commands alone update $\mathbf h_k$, predict $\widehat{\mathbf a}_k$, and
reconstruct
$\widehat{\mathbf q}_k$
and
$\widehat{\mathbf P}_k$,
without online shape sensing.

We use $n_h=10$, $L=16$, and $n_a=8$, giving
$\boldsymbol\psi\in\mathbb R^{27}$ and
$\mathbf W\in\mathbb R^{8\times27}$, with 216 stored readout
coefficients. RBF centers are fitted to standardized training
states using weighted $k$-means with $k$-means++ initialization.
Validation selected $\lambda=10^{-2}$; the resulting
seed-dependent RBF bandwidths satisfy
$\sigma\in[1.0243,1.2847]$ across the five fits.

\subsection{Differentiable State-Space Form and Local Linearization}
\label{sec:control_linearization}

The complete predictor can be written in nonlinear discrete-time
state-space form as
\begin{equation}
\begin{aligned}
\mathbf h_k
&=f_h(\mathbf h_{k-1},\mathbf u_k,\Delta t_k),\\
\widehat{\mathbf P}_k
&=g_{\boldsymbol\Theta}(\mathbf h_k)
=\mathcal K\!\left(
\mathbf q_0+
\boldsymbol\Phi\mathbf W\Delta\boldsymbol\psi_k
\right),
\end{aligned}
\label{eq:complete_predictor}
\end{equation}
where $f_h$ is the deterministic history-state update and
$g_{\boldsymbol\Theta}$ is the identified history-to-shape output map. Linearization along a nominal trajectory gives
\begin{equation}
\delta\mathbf h_k
=
\mathbf A_k\delta\mathbf h_{k-1}
+\mathbf B_k\delta\mathbf u_k,
\qquad
\operatorname{vec}
(\delta\widehat{\mathbf P}_k^{\mathsf T})
=
\mathbf C_k\delta\mathbf h_k,
\label{eq:local_state_space}
\end{equation}
where
$\operatorname{vec}(\mathbf P_k^{\mathsf T})
=[\mathbf p_{1,k}^{\mathsf T},\ldots,
\mathbf p_{N,k}^{\mathsf T}]^{\mathsf T}\in\mathbb R^{2N}$ stacks the
centerline coordinates pointwise, and
\begin{equation}
\mathbf A_k=
\frac{\partial f_h}{\partial\mathbf h_{k-1}},
\qquad
\mathbf B_k=
\frac{\partial f_h}{\partial\mathbf u_k},
\qquad
\mathbf C_k=
\frac{\partial
\operatorname{vec}(\widehat{\mathbf P}_k^{\mathsf T})}
{\partial\mathbf h_k}.
\label{eq:state_space_jacobians}
\end{equation}

Applying the chain rule to the output map yields
\begin{equation}
\mathbf C_k
=
\mathbf J_{\mathcal K,k}
\boldsymbol\Phi\mathbf W
\mathbf J_{\psi,k}\mathbf S_h^{-1},
\qquad
\mathbf J_k^u
=
\frac{\partial
\operatorname{vec}(\widehat{\mathbf P}_k^{\mathsf T})}
{\partial\mathbf u_k}
=
\mathbf C_k\mathbf B_k,
\label{eq:control_jacobians}
\end{equation}
where
$\mathbf J_{\psi,k}
=\partial\boldsymbol\psi/\partial\overline{\mathbf h}_k$
and
$\mathbf J_{\mathcal K,k}
=\partial\operatorname{vec}(\mathcal K(\mathbf q)^{\mathsf T})
 /\partial\mathbf q|_{\widehat{\mathbf q}_k}$.
The command Jacobian captures the instantaneous history-state response
through $\mathbf B_k$, while multi-step sensitivities propagate through
$\mathbf A_k$. Because all model components are differentiable, these
Jacobians are obtained analytically without finite differences and provide
a local sensitivity model for future gradient-based planning and control.

\section{Experimental Evaluation}
\label{sec:experimental_evaluation}

The experiments evaluate full-centerline prediction accuracy; isolate the
roles of history encoding, reduced-order shape representation, and the
history-to-modal mapping; and assess computational properties relevant to
future online optimization. Together, these analyses provide empirical
support for the contributions summarized in
Section~\ref{sec:introduction}.

All design choices were fixed using training and validation data before
test evaluation. Controlled comparisons retain the same split and all
components not under study. Errors are averaged by trajectory, with
test-trajectory uncertainty and training-seed variability reported
separately.

\subsection{Experimental Setup and Split Protocol}
\label{sec:platform_preprocessing}

\begin{figure}[t]
\centering
\includegraphics[width=\columnwidth]{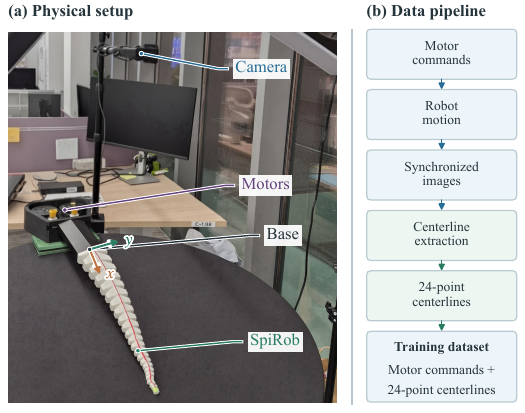}
\caption{Experimental setup and data acquisition:
(a) physical SpiRob setup;
(b) pipeline for synchronized tendon commands and
24-point vision-derived centerline references.}
\label{fig:experimental_setup}
\end{figure}

Figure~\ref{fig:experimental_setup} shows the physical prototype and data
acquisition system. The $443.95\,\mathrm{mm}$ backbone
centerline was represented by $N=24$ arc-length-ordered points corresponding to the
physical segment locations. Rather
than sampling a uniform command grid, the identification trajectories
span free-space contraction and release at multiple rates, holds,
reversals, command revisits, and large-workspace excursions.
The dataset prioritizes trajectory diversity over dense repetition. Prescribed history updates and kinematics constrain the learning problem, whose supervised readout contains only 216 entries.

The synchronized nominal corpus contains 62 complete trajectories with command--centerline data recorded at $240\,\mathrm{Hz}$.
Complete trajectories were partitioned by motion variant into 37 training, 11
validation, and 14 test records, with no frame crossing subsets.
Table~\ref{tab:protocol_coverage} reports their command coverage.

\begin{table}[t]
\centering
\caption{Complete-trajectory split and command coverage.}
\label{tab:protocol_coverage}
\scriptsize
\setlength{\tabcolsep}{2.4pt}
\renewcommand{\arraystretch}{1.02}
\begin{tabular*}{\columnwidth}{@{\extracolsep{\fill}}lrrr@{}}
\toprule
Split & Traj. & Peak amplitude [mm] & Peak speed [mm/s] \\
\midrule
Training & 37 & 111.80--427.60 & 219.78--475.13 \\
Validation & 11 & 141.98--375.61 & 241.75--419.10 \\
Test & 14 & 124.99--428.88 & 263.73--441.85 \\
\bottomrule
\end{tabular*}
\par\smallskip\noindent
\parbox{\columnwidth}{\scriptsize Ranges are over trajectory maxima. Amplitude
is maximum absolute tendon displacement from the command reference, and speed is
the maximum across tendons of 50-ms backward differences.}
\end{table}

Every test tendon-speed coordinate lies within its training range, 13 test
trajectories also remain entirely within the training command bounds, while
one exceeds the maximum training amplitude by $1.28\,\mathrm{mm}$ ($0.30\%$). The
evaluation therefore measures generalization to held-out motion variants within the sampled free-space regime, rather than extrapolation.

An ordered-keypoint network trained on manually annotated backbone polylines provides the vision reference. After matching endpoint conventions, its centerlines showed a dataset-wide mean pointwise discrepancy below $7\,\mathrm{mm}$ relative to a separately implemented,
training-free marker-segmentation and graph-tracing pipeline. Network outputs were spatially and temporally smoothed offline, resampled to 24 arc-length-spaced points, base-aligned, and synchronized to motor commands using ROS-bag timestamps.

The PCA basis, state normalization, RBF centers, and readout are fitted with
training data only. Validation selects the history representation, modal
dimension, feature family and size, bandwidth rule, and ridge regularization.
The final model uses 10 state coordinates, 16 RBFs, and eight bend modes.
Each reported seed repeats only the training-stage RBF-center initialization and readout fitting without any test-set refitting.

The primary accuracy metric is mean pointwise Euclidean error because it directly measures the
physical separation, in millimeters, between corresponding predicted and
measured centerline points and is invariant to the choice of planar coordinate
axes. For trajectory $r$ with $K_r$ evaluated samples, the metric is

\begin{equation}
e_{\mathrm{MEE}}^{(r)}
=
\frac{1}{K_rN}
\sum_{k=1}^{K_r}\sum_{i=1}^{N}
\left\lVert
\widehat{\mathbf p}_{i,k}^{(r)}
-\mathbf p_{i,k}^{(r)}
\right\rVert_2,
\label{eq:trajectory_body_mee}
\end{equation}

The headline value is the unweighted mean of the 14 test trajectory errors. A
percentile interval resamples complete trajectories, while sample SD across
fits describes training stochasticity. 

\subsection{Held-Out Full-Body Reconstruction}
\label{sec:heldout_reconstruction}

Table~\ref{tab:nominal_results} summarizes the full centerline reconstruction performance. Across five training seeds and 14 held-out trajectories, the proposed model
achieved a mean pointwise Euclidean error of
$16.05\pm0.26\,\mathrm{mm}$, corresponding to
$3.62\pm0.06\%$ of backbone length. Coordinate MAE and coordinate
RMSE were $10.25\pm0.15\,\mathrm{mm}$ and
$17.63\pm0.33\,\mathrm{mm}$, respectively. Body RMSE, computed
from squared Euclidean point errors, was
$24.93\pm0.46\,\mathrm{mm}$. These values are trajectory-balanced
means $\pm$ SD across seeds. The 95\% whole-trajectory bootstrap
interval for mean Euclidean error was
$12.00$--$20.83\,\mathrm{mm}$. Seed-averaged trajectory mean
Euclidean errors had a median of $14.10\,\mathrm{mm}$, an
interquartile range of $10.48$--$19.16\,\mathrm{mm}$, and a
worst case of $38.19\,\mathrm{mm}$. 

\begin{table}[t]
\centering
\caption{Held-out complete-backbone Euclidean errors.}
\label{tab:nominal_results}
\footnotesize
\setlength{\tabcolsep}{3pt}
\renewcommand{\arraystretch}{1.04}
\begin{tabular*}{\columnwidth}{@{\extracolsep{\fill}}lr@{}}
\toprule
Metric & Value \\
\midrule
Mean pointwise error [mm] & $16.05\pm0.26$ \\
95\% trajectory-bootstrap CI [mm] & $12.00$--$20.83$ \\
Normalized mean error [\% length] & $3.62\pm0.06$ \\
Median trajectory mean [mm] & $14.10$ \\
Trajectory-mean IQR [mm] & $10.48$--$19.16$ \\
Best trajectory mean [mm] & $5.80$ \\
Worst trajectory mean [mm] & $38.19$ \\
Body RMSE [mm] & $24.93\pm0.46$ \\
\bottomrule
\end{tabular*}
\par\smallskip\noindent
\parbox{\columnwidth}{\footnotesize
 The CI uses 100,000
whole-trajectory bootstrap resamples of seed-averaged errors,
conditional on the fitted models.}
\end{table}

\begin{figure*}[t]
\centering
\includegraphics[width=\textwidth]{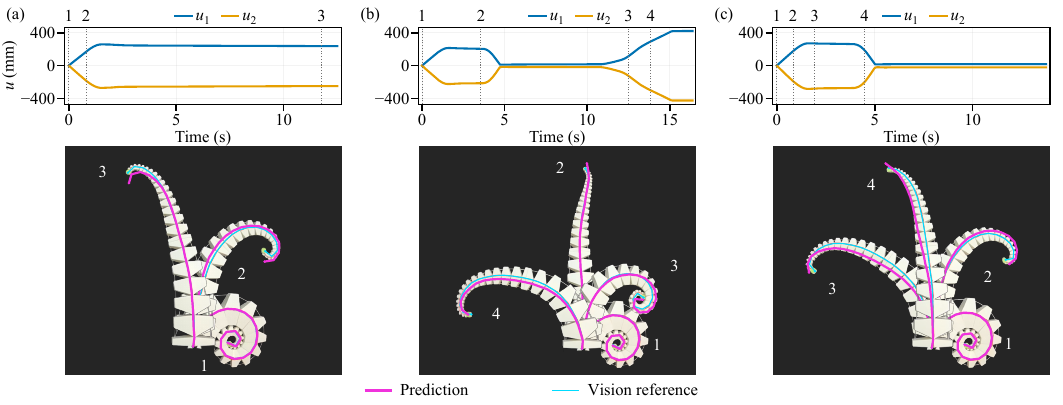}
\caption{Selected full-body reconstructions under
(a) loading followed by a sustained hold,
(b) loading, release, an intermediate hold, and reloading
to a larger command amplitude, and
(c) loading followed by release and a sustained hold.
Each column shows tendon commands above the corresponding
shape overlays. Numbered markers identify matched snapshot
times; snapshot 1 is the initial configuration.}
\label{fig:qualitative_predictions}
\end{figure*}

Figure~\ref{fig:qualitative_predictions} shows three held-out records chosen
to span loading, holding, release, and reloading phases. The overlays illustrate where the aggregate error occurs along the backbone. They are qualitative complements to the complete-cohort statistics.

\subsection{Structured Command History}
\label{sec:structured_history}

Table~\ref{tab:history_baselines} compares history representations on test trajectories.
Current command alone gives a mean pointwise Euclidean error of
$19.92\,\mathrm{mm}$. Adding rate reduces the error to
$18.11\,\mathrm{mm}$, while command with path memory achieves
$16.24\,\mathrm{mm}$. Combining all components reaches
$16.05\,\mathrm{mm}$, a $19.4\%$ reduction relative to current
command alone.

The validation-selected, equal-dimensional sparse-window baseline concatenates five
command samples at lags $\{0,15,30,45,60\}$, spanning
$0.25\,\mathrm{s}$ at $240\,\mathrm{Hz}$ and yielding 10 inputs.
Its mean Euclidean error is $19.40\,\mathrm{mm}$. The complete
model reduces this error by $17.3\%$. The vector and scalar stop comparison isolates complementary
benefits from coupled memory and nonlinear history-to-shape mapping.

\begin{table}[t]
\centering
\caption{History-state and readout ablations.}
\label{tab:history_baselines}
\scriptsize
\setlength{\tabcolsep}{3pt}
\renewcommand{\arraystretch}{1.02}
\begin{tabular*}{\columnwidth}{@{\extracolsep{\fill}}lrr@{}}
\toprule
\multicolumn{2}{l}{History representation (RBF-16)}
  & MEE [mm] \\
\midrule
\multicolumn{2}{l}{Current command}
  & $19.92\pm0.31$ \\
\multicolumn{2}{l}{Command + rate}
  & $18.11\pm0.26$ \\
\multicolumn{2}{l}{Command + path memory}
  & $16.24\pm0.21$ \\
\multicolumn{2}{l}{Command + rate + path memory}
  & $\mathbf{16.05\pm0.26}$ \\
\multicolumn{2}{l}{Sparse command window}
  & $19.40\pm0.14$ \\
\midrule
Memory coupling & Linear & RBF-16 \\
\midrule
Scalar stops & $22.15$ & $17.13\pm0.39$ \\
Vector stops & $21.16$ & $16.05\pm0.26$ \\
\bottomrule
\end{tabular*}
\par\smallskip\noindent
\parbox{\columnwidth}{\scriptsize
MEE: mean pointwise Euclidean error [mm], 
$\pm$: SD across five seeds}
\end{table}

To test command ambiguity without selecting on reference shape or model error,
we form within-trajectory pairs $\mathcal P_r$ satisfying
$\norm{\mathbf u_{r,k}-\mathbf u_{r,\ell}}_2<0.2\,\mathrm{mm}$, temporal
separation of at least $1\,\mathrm{s}$, and an intervening excursion of at
least $10\,\mathrm{mm}$ from the earlier command. This yields 195 pairs in
eight test trajectories. Although their commands are nearly equal, the
processed reference centerlines have a median pointwise separation of
$20.12\,\mathrm{mm}$ (IQR $10.90$--$47.05\,\mathrm{mm}$).

\begin{figure}[t]
\centering
\includegraphics[width=\columnwidth]{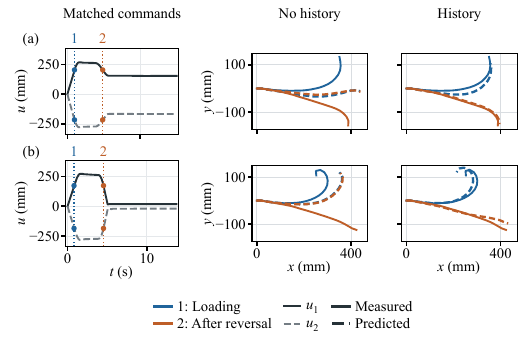}
\caption{Nearly equal commands reached during loading (blue) and after
reversal (orange) produce different measured shapes. Solid and dashed
curves show measured and predicted centerlines, respectively. Mean
Euclidean errors for the no-history/history models, averaged over both
instants and 24 points, are (a) $41.02/9.42\,\mathrm{mm}$ and
(b) $47.58/9.16\,\mathrm{mm}$. Vertical markers indicate the matched
instants (seed 41).}
\label{fig:history_ambiguity}
\end{figure}

For each matched pair, we average the pointwise Euclidean
errors over its two endpoints, then average equally over
pairs within each trajectory and over the eight contributing
trajectories. Bootstrap resampling preserves all pairs
within each trajectory. The current-command model scores $22.72\pm0.02\,\mathrm{mm}$, whereas the
structured-history model scores $16.08\pm0.60\,\mathrm{mm}$, a $29.2\%$
reduction. The trajectory-level paired improvement is $6.63\,\mathrm{mm}$
(95\% trajectory-cluster bootstrap CI $0.49$--$12.99\,\mathrm{mm}$). Figure~\ref{fig:history_ambiguity} shows two
representative cases.

\subsection{Reduced-Order Full-Body Representation}
\label{sec:output_representation_results}

Table~\ref{tab:output_representation} compares the output representations
while fixing the structured-history input and RBF-16 map.
Modal models predict PCA coefficients of the 22 bend coordinates and use
the fixed-length decoder to reconstruct 48 Cartesian coordinates. The bend
baseline predicts all bend coordinates, whereas the Cartesian baseline
bypasses the geometric decoder.

\begin{table}[t]
\centering
\caption{Output-representation ablation.}
\label{tab:output_representation}
\scriptsize
\setlength{\tabcolsep}{2.5pt}
\renewcommand{\arraystretch}{1.02}
\begin{tabular*}{\columnwidth}
{@{\extracolsep{\fill}}lrrr@{}}
\toprule
Output & Dim. & Coeff. & MEE [mm] \\
\midrule
Modes & 2 & 54 & $25.72\pm0.19$ \\
Modes & 3 & 81 & $18.42\pm0.19$ \\
Modes & 7 & 189 & $16.10\pm0.26$ \\
\textbf{Modes} & \textbf{8} & \textbf{216}
  & $\mathbf{16.05\pm0.26}$ \\
Modes & 9 & 243 & $16.13\pm0.24$ \\
\midrule
Bend coordinates & 22 & 594 & $16.39\pm0.26$ \\
Cartesian centerline & 48 & 1,296 & $46.33\pm0.51$ \\
\bottomrule
\end{tabular*}
\par\smallskip\noindent
\parbox{\columnwidth}{\scriptsize
MEE is trajectory-balanced mean pointwise Euclidean error. \emph{Coeff.}: stored ridge-readout coefficients.
$\pm$: SD across five seeds.}
\end{table}

Prediction error is minimum with eight modes. The corresponding oracle reconstruction
MEE is $7.34\,\mathrm{mm}$. This measures truncation when decoding projected reference rather than prediction error.
Eight-mode representation uses $63.6\%$ and $83.3\%$ fewer readout coefficients than
bend and Cartesian prediction, respectively. Its lower
prediction error supports reduced-order bend coordinates
combined with fixed-length reconstruction.

\subsection{Lightweight History-to-Modal Prediction}
\label{sec:history_modal_results}

Two experiments evaluate the learned map from the fixed 10-dimensional
history state to the fixed eight-dimensional modal output.

\paragraph{Map architecture}
Table~\ref{tab:map_comparison} compares Gaussian RBF
maps with different center counts against 16 random
Fourier features (RFF-16) and a reference-weighted
MLP with architecture $10$--$9$--$9$--$8$, SiLU
hidden activations, and a linear output layer.
The history state, output basis, geometric decoder,
data split, and training sample weights are shared.

\begin{table}[t]
\centering
\caption{History-to-modal mapping ablation.}
\label{tab:map_comparison}
\scriptsize
\setlength{\tabcolsep}{2.5pt}
\renewcommand{\arraystretch}{1.02}
\begin{tabular*}{\columnwidth}
{@{\extracolsep{\fill}}lrr@{}}
\toprule
Map & Param. & MEE [mm] \\
\midrule
RBF-8 & 152 & $17.38\pm0.37$ \\
\textbf{RBF-16} & \textbf{216}
  & $\mathbf{16.05\pm0.26}$ \\
RBF-33 & 352 & $16.51\pm0.82$ \\
RFF-16 & 216 & $19.64\pm0.52$ \\
MLP & 269 & $19.46\pm1.00$ \\
\bottomrule
\end{tabular*}
\par\smallskip\noindent
\parbox{\columnwidth}{\scriptsize
MEE: trajectory-balanced mean pointwise Euclidean error. $\pm$: SD across five seeds. Param.: stored readout/network parameters.}
\end{table}

RBF-16 achieves the lowest mean Euclidean error, reducing
error by $7.7\%$, $18.3\%$, and $17.5\%$ relative to RBF-8,
RFF-16, and the MLP, respectively. Increasing to 33 centers
provides no observed improvement and increases seed variability,
supporting RBF-16 as a compact accuracy--complexity trade-off.

\paragraph{Learned temporal baselines}

Table~\ref{tab:neural_baselines} compares RBF-16 with compact and large
GRU, LSTM, and causal-TCN models. All models predict the same eight modal
coordinates and use the same decoder. The compact/large recurrent models
use one layer with 8/149 GRU units and 7/129 LSTM units. The compact/large
TCNs use 4/54 channels and nine causal layers with kernel size 3 and
dilations $2^0,\ldots,2^8$. Temporal context, optimization, checkpoints,
and early stopping were selected using validation data.

\begin{table}[t]
\centering
\caption{Temporal-model comparison with the shared
eight-mode decoder.}
\label{tab:neural_baselines}
\scriptsize
\setlength{\tabcolsep}{3pt}
\renewcommand{\arraystretch}{1.02}
\begin{tabular*}{\columnwidth}
{@{\extracolsep{\fill}}llrr@{}}
\toprule
Model & Capacity & Param. & MEE [mm] \\
\midrule
\textbf{RBF-16}
 & Compact & \textbf{216} & $\mathbf{16.05\pm0.26}$ \\
\midrule
GRU
 & Compact & 360 & $22.23\pm1.52$ \\
 & Large & 69,591 & $17.66\pm1.57$ \\
LSTM
 & Compact & 372 & $24.48\pm1.76$ \\
 & Large & 69,668 & $22.81\pm2.06$ \\
Causal TCN
 & Compact & 484 & $25.20\pm2.93$ \\
 & Large & 71,234 & $20.37\pm0.77$ \\
\bottomrule
\end{tabular*}
\par\smallskip\noindent
\parbox{\columnwidth}{\scriptsize
MEE: trajectory-balanced mean pointwise Euclidean error. Param.: stored ridge coefficients or neural
weights and biases. $\pm$: seed SD; compact neural models use three seeds; large models use five.}
\end{table}

\begin{figure}[t]
\centering
\includegraphics[width=\columnwidth]{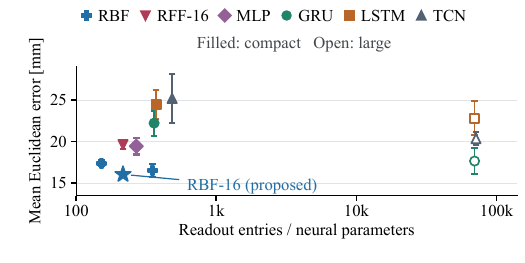}
\caption{Mean Euclidean error versus coefficients fitted by supervised
regression, with the shared eight-mode decoder. The proposed model uses
a 216-coefficient readout and stores 608 values in total. Filled/open
markers indicate compact/large models; bars show seed SD.}
\label{fig:accuracy_complexity}
\end{figure}

RBF-16 reduces mean Euclidean error by $27.8$--$36.3\%$
relative to compact neural baselines and by $9.1\%$ relative
to the best large baseline, GRU, which uses approximately
70,000 parameters. These results favor structured history
with a compact nonlinear map over the evaluated recurrent
and convolutional models. These results are summarized in Fig.~\ref{fig:accuracy_complexity}.

\subsection{Model Complexity and Computational Properties}
\label{sec:computational_properties}

In addition to prediction accuracy, we evaluated the storage requirements,
causal consistency, execution time, and analytic derivatives of the proposed
model. The complete eight-mode RBF-16 predictor stores 608 numeric values with 216 readout entries, 160 RBF-center coordinates,
one bandwidth, 20 normalization values, 176 modal-basis
entries, 22 reference bends, and 13 fixed configuration
values. The raw float64 payload is $4.864\,\mathrm{kB}$,
excluding file-format overhead and runtime state.

Sequential causal evaluation agreed with batch evaluation to a maximum
absolute Cartesian-coordinate discrepancy of
\(1.23\times10^{-14}\,\mathrm{m}\), confirming that predictions can be
generated sample by sample without access to future commands. Runtime was
measured on one pinned Intel Core Ultra~9 275HX core across five repetitions
totaling 150,000 sequential evaluations. The median/P99 latencies were
\(27.08/34.51\,\mu\mathrm{s}\) for prediction alone and
\(50.43/64.59\,\mu\mathrm{s}\) for prediction with the Cartesian Jacobian.
These P99 latencies correspond to \(0.83\%\) and \(1.55\%\), respectively,
of the \(240\,\mathrm{Hz}\) sampling period, with no deadline exceedances
observed.

The analytic modal and Cartesian Jacobians were also compared with
coordinate-wise central differences at 370 held-out states. Their maximum
relative errors were \(4.57\times10^{-10}\) and
\(1.46\times10^{-9}\), respectively, confirming numerical consistency of
the implemented derivatives.

\section{Conclusion}
\label{sec:conclusion}

We introduced a compact command-only model for history-dependent
full-centerline prediction of a tendon-driven continuum robot. The model
combines a finite-dimensional history state with reduced bend modes and
fixed-length kinematics, separating temporal memory from spatial
representation. Across 14 held-out physical trajectories, it achieved a
mean pointwise error of $16.05\pm0.26\,\mathrm{mm}$ and outperformed the
evaluated current-command, finite-window, recurrent, and convolutional
baselines. Matched-command analysis showed that structured history improves
prediction for similar commands reached through different loading paths.
The resulting predictor is causal, lightweight, and analytically
differentiable, making it suitable for future optimization-based planning
and control. Future work will address contact, varying payload and
pretension, out-of-plane deformation, and closed-loop validation.

\bibliographystyle{IEEEtran}
\bibliography{spirob_refs}

\end{document}